\documentclass[10pt,twocolumn,letterpaper]{article}
\def\preprint{}  
\usepackage[pagenumbers]{cvpr}
\usepackage{amsmath,amssymb,booktabs,graphicx,multirow,array,tabularx}
\usepackage{colortbl} 
\definecolor{FIRST}{HTML}{d4e9d8}  
\definecolor{SECOND}{HTML}{fdf3d0} 
\definecolor{ALLBG}{gray}{0.93}       
\usepackage{microtype}
\usepackage{soul} 
\usepackage{stfloats} 
\usepackage{amsthm}

\usepackage{tikz}
\usetikzlibrary{arrows.meta,positioning,calc}

\newcommand{\E}{\mathbb{E}}
\newcommand{\phys}{\mathcal{S}}

\newcommand{\cmark}{$\checkmark$} 
\definecolor{GAIN}{HTML}{2e7d4f}

\usepackage{marvosym} 
\definecolor{cvprblue}{rgb}{0.21,0.49,0.74}
\usepackage[pagebackref,breaklinks,colorlinks,allcolors=cvprblue]{hyperref}
\def\confName{CVPR}
\def\confYear{2027}
\makeatletter
\def\ps@preprint{\let\@oddhead\@empty\let\@evenhead\@empty
  \def\@oddfoot{\rlap{\footnotesize Preprint. Under review. $^{\textrm{\Letter}}$Corresponding author.}\hfil\thepage\hfil}\let\@evenfoot\@oddfoot}
\makeatother
\title{PhysGenHOI: Physics-Conditioned Hand--Object Interaction Video Generation}
\author{Binzhu Xie$^{1}$\quad Sicheng Zhang$^{2}$\quad Hao Xu$^{3}$\quad Donghao Zhou$^{1}$\\
Muzammal Naseer$^{2}$\quad Pheng-Ann Heng$^{1}$\quad Shi Qiu$^{1,\textrm{\Letter}}$\\[4pt]
{\normalsize $^{1}$Department of Computer Science and Engineering, The Chinese University of Hong Kong}\\
{\normalsize $^{2}$Department of Computer Science, Khalifa University\qquad $^{3}$Adobe Research}\\
{\tt\small \{bzxie,shiqiu\}@cse.cuhk.edu.hk}}
\begin{document}
\twocolumn[{%
\renewcommand\twocolumn[1][]{#1}%
\maketitle
\begin{center}
    \centering
    \captionsetup{type=figure}
    \includegraphics[width=0.96\textwidth]{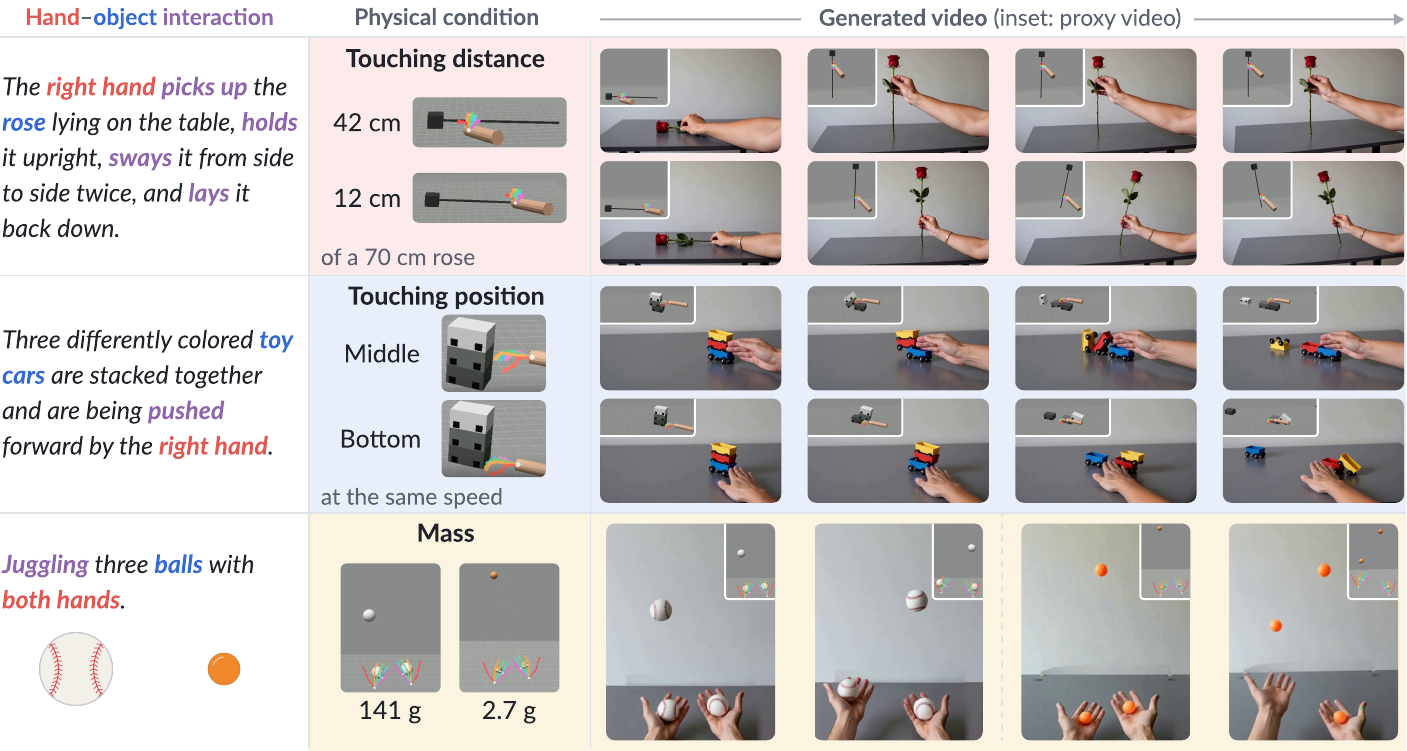}
    \captionof{figure}{\textbf{PhysGenHOI generates hand--object interaction videos on different physical condition.} 
\textit{Top:} The rose swings with different amplitudes as the hand’s distance from the bloom changes the applied \textbf{torque}. \textit{Middle:} The toy cars follow different trajectories when pushed by the hand at different locations but at the same speed, showing the effect of \textbf{friction}. \textit{Bottom:} The hand lifts the lighter table-tennis ball farther than the heavier baseball, and the ball reaches a higher peak, illustrating the effect of \textbf{mass}.}
    \label{fig:teaser}
\end{center}%
}]
\thispagestyle{preprint}
\begin{abstract}
Video generation models synthesize visually plausible hand--object interactions, yet visual plausibility does not imply physical validity.
How an object is manipulated by a hand depends on both the object's physical properties and the way the hand interacts with it.
The same hand action can produce different object responses under different physical conditions. 
%
%
We propose PhysGenHOI, a framework that generates hand--object interaction videos aligned with the physical condition.
Specifically, we introduce explicit physical reasoning to generate a physics program, and verify it in simulation.
In addition, we retrieve a hand motion according to the interaction type and fit it to the object, ensuring the coordination between the hand action and the simulated response.
The simulated object response and fitted hand motion together form PhysState, which conditions a pretrained video model.
Moreover, we apply a dedicated physics-reward optimization to encourage the generated hand and object motions to follow PhysState while maintaining background consistency.
Experiments on 300 configurations spanning physical quantities of mass, mass distribution, friction, restitution, torque, and fragility show improved physical consistency and visual realism over state-of-the-art baselines.
PhysGenHOI also generates frame-aligned human--robot video pairs in a pick-and-place case, demonstrating potential use in scalable robot learning.\ifdefined\preprint{} Project page: \url{https://binzhuxie.github.io/PhysGenHOI/}.\fi

\end{abstract}

\section{Introduction}
\label{sec:intro}
Recent advances in generative AI have enabled realistic hand--object interaction synthesis, creating opportunities for interactive content creation, embodied simulation, and manipulation data generation~\cite{akkerman2025interdyn,sudhakar2024coshand,sun2026handworld}.
With the scaling of Diffusion Transformers (DiTs), synthesized videos have achieved high visual quality: hand looks natural, motion is smooth, and object remains consistent~\cite{wan2025,minimax2026h3,nvidia2026cosmos3}. As visual quality enhances, a fundamental question remains: \textbf{\textit{Is a visually plausible interaction also physically valid?}}

An object's response is mainly influenced by two coupled factors: its \textit{physical properties}, such as mass and friction, and its \textit{interaction with the hand}, including the location and manner of contact.
As shown in~\cref{fig:teaser}, a rose shaken in the same way exhibits different swing amplitudes depending on the distance between the hand and the bloom, while a toy car follows different trajectories depending on friction and where the hand pushes it.
Consequently, the same hand motion can produce different object responses under different physical conditions.
A visually plausible object trajectory may still be inconsistent with the hand's contact location, movement direction, or speed.
Previous work generates hand--object interaction videos by controlling hand motion~\cite{akkerman2025interdyn,sudhakar2024coshand,pang2025manivideo,sun2026handworld}, while the object's response is implicitly generated by the video model.
Other work incorporates physics into video generation through forces~\cite{gillman2025forceprompting}, goals~\cite{gillman2026goalforce}, or simulation~\cite{liu2024physgen,liang2026cvm,chen2026physloop} to control object motion, but does not explicitly model how the hand acts on the object.
To generate hand--object interaction videos that reflect the specified physical conditions, we need to derive the object's response from those conditions and coordinate the hand and object motions throughout generation.

%
We propose \textbf{PhysGenHOI}, a framework for physics-conditioned hand--object interaction video generation.
Instead of relying on the video model to implicitly generate the object's response, PhysGenHOI explicitly derives this response from the specified physical conditions before video generation.
Specifically, we disentangle the video generation of an interaction into three stages: physical reasoning, hand reasoning, and visual synthesis.
First, a \emph{Physics Agent} derives a physical formulation from the condition, writes a physics program, and verifies the program in simulation to obtain the object's response. 
Second, a \emph{Hand Agent} infers the interaction type, retrieves a matching hand motion from a pre-defined motion zoo, and fits it to the object.
The outputs of the Physics Agent and Hand Agent together form \emph{PhysState}, a dedicated interface between reasoning and generation processes.
Third, PhysState is rendered into a proxy video and compiled into a prompt, which jointly condition a pretrained video generation model to synthesize the final video.
We further introduce a physics-reward optimization that aligns the foreground (\ie, the hand and the object) of generated videos with PhysState while maintaining the background consistent.
Experiments show that PhysGenHOI improves physical consistency over state-of-the-art baselines and supports the generation of frame-aligned human--robot video pairs for potential use in robot learning.

In summary, our contributions are threefold:
\begin{itemize}
\item We propose PhysGenHOI, a framework for physics-conditioned hand--object interaction video generation that accounts for the object responses on physical properties and hand actions.
\item We decompose video generation into three stages: physical reasoning, hand reasoning, and visual synthesis. We further introduce physics-reward optimization to align the generated hand and object motions with PhysState.
\item We construct a dataset of 300 hand--object interaction configurations spanning six physical quantities. Comprehensive evaluation on human study and physical measurement shows that PhysGenHOI achieves state-of-the-art performance with potential for robot learning applications.
\end{itemize}
\section{Related Work}
\label{sec:related}
\textbf{Hand--object video generation.}\quad Video diffusion models have been adapted to interactions by conditioning on the hand.
InterDyn~\cite{akkerman2025interdyn}, ManiVideo~\cite{pang2025manivideo}, HVG-3D~\cite{chen2026hvg} and PAM~\cite{gao2026pam} generates interaction videos conditioned on a given hand--object motion.
HandWorld~\cite{sun2026handworld}  and SViMo~\cite{NEURIPS2025_6f08ce5b} generate video and hand motion jointly, TASTE-Rob~\cite{zhao2025tasterob} targets task-oriented interactions for robot learning, and AgentHOI~\cite{huang2026agentho} plans the interaction with several agents before generation.
In 3D, Text2HOI~\cite{cha2024text2hoi} synthesizes hand--object motions from text descriptions, and MACS~\cite{shimada2024macs} further incorporates object mass as a conditioning factor.
Despite their ability to control hand motions or learn interaction patterns from data, these methods leave the object's physical response largely implicit in the generation process. In contrast, our framework explicitly takes physical conditions as inputs and computes the object's response prior to video generation, enabling physical constraints to directly guide the synthesis of hand--object interactions.\\
\textbf{Physics in video generation.}\quad Existing physics-aware video generation methods fall into three lines.
PhysGen~\cite{liu2024physgen} simulates rigid bodies from an image and renders their states with a generative model, while PSIVG~\cite{foo2026psivg} integrates simulation into the generation loop. Other methods (GPT4Motion~\cite{lv2024gpt4motion}, Code Video Model~\cite{liang2026cvm}, and VideoCoCo~\cite{li2026videococo}) use language models to generate programs whose rendered outputs guide video synthesis. ProxyUp~\cite{zhou2026proxyup} further introduces proxy representations to guide generation without additional training. PhysLoop~\cite{chen2026physloop} refines a simulation built by a language-model agent into the final video, but covers only passive events without a hand, and its final video is not aligned with the simulated motion. The second line exposes physical controls directly to the model. Force Prompting~\cite{gillman2025forceprompting} conditions on applied forces, Goal Force~\cite{gillman2026goalforce} on forces that the scene is expected to produce, and Motion Prompting~\cite{geng2025motionprompting} on point trajectories. The third line improves physical consistency through post-training optimization, either via iterative prompt refinement, as in PhyT2V~\cite{xue2025phyt2v}, or reward-based optimization, as in PhysRVG~\cite{zhang2026physrvg} and NewtonRewards~\cite{le2025newton}.
These methods primarily focus on modeling object dynamics, with limited attention to how hand actions and contact conditions influence the object's response.
Our framework accounts for this interaction context by using the object's simulated response and a compatible hand motion as a shared reference to guide video generation.

\section{PhysGenHOI}
\label{sec:method}
\begin{figure*}[t]
    \centering
    \includegraphics[width=\textwidth]{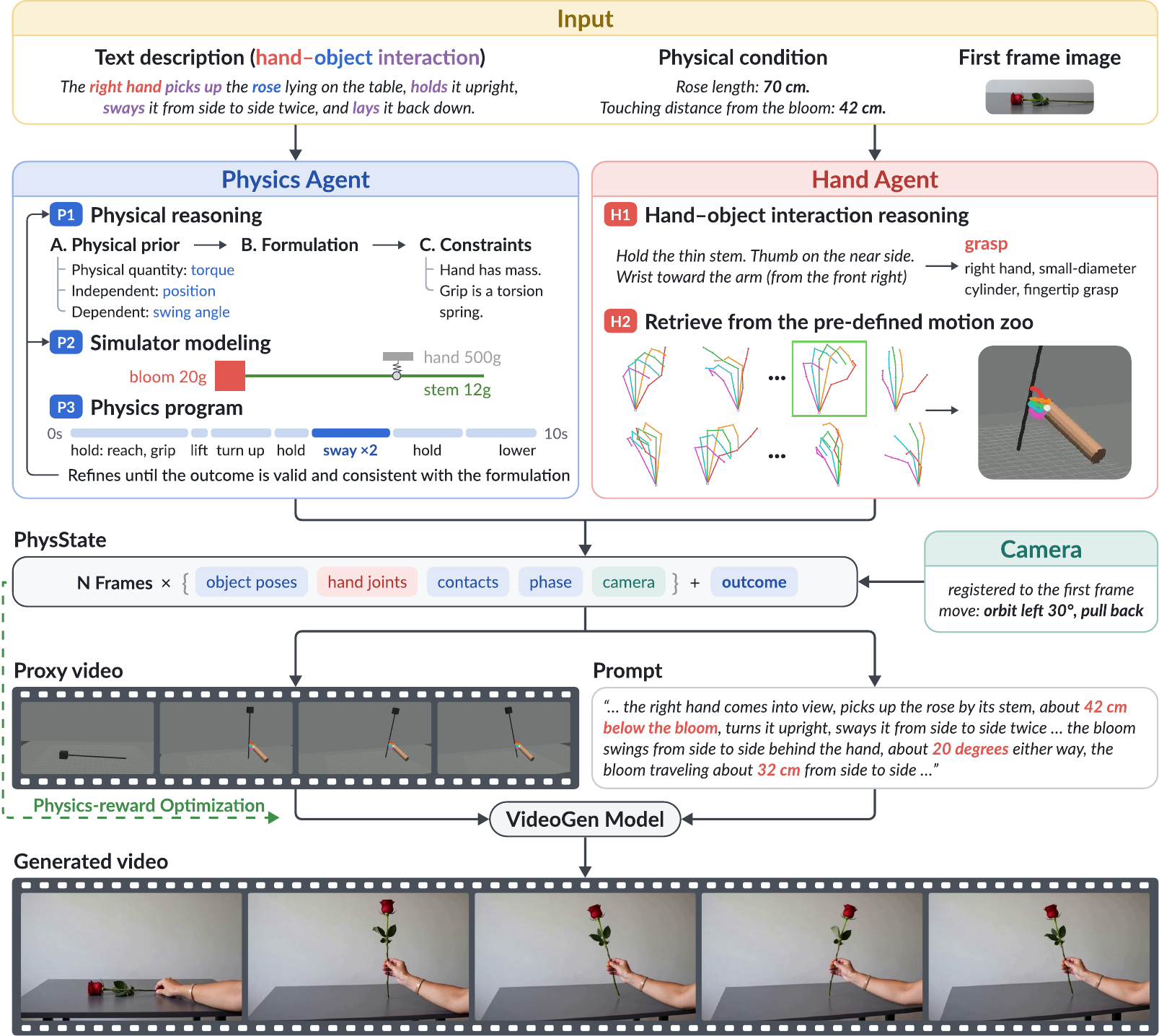}
\caption{\textbf{PhysGenHOI.} The input is a text description of a hand--object interaction, a physical condition, and a first-frame image. The Physics Agent reasons about the physics, models the scene in a simulator, and writes a physics program; the Hand Agent infers the interaction type and retrieves a matching hand motion. Executing the program with the retrieved hand motion yields PhysState, which is rendered into a proxy video and compiled into a prompt, conditioning the video generation model together with the first frame.}
\label{fig:framework}
\end{figure*}

As shown in~\cref{fig:framework}, PhysGenHOI proceeds in three stages: physical reasoning, hand reasoning, and visual synthesis. A Physics Agent determines how the object responds under the given physical condition (\cref{sec:method:physics}), a Hand Agent provides the matching hand motion (\cref{sec:method:hand}), and their outputs form PhysState, which conditions a pretrained video generation model (\cref{sec:method:video}).
A physics-reward optimization further regulates the generated videos with PhysState (\cref{sec:optimization}).

\subsection{Physics Agent}
\label{sec:method:physics}
Following prior studies of physical understanding and object manipulation~\cite{wu2016physics101,tung2023physionpp,westling1984grip,johansson2009coding,gorniak2010fragile}, we consider six main physical quantities: mass, friction, mass distribution, restitution, torque, and fragility.
The Physics Agent takes a text description of the hand--object interaction, a physical condition, and optionally a first-frame image, builds a physically grounded simulation, and verifies that its result is consistent with the condition in three steps.\\
\textbf{Physical analysis.}\quad The agent first establishes a physical specification with three parts (Step P1 in \cref{fig:framework}).
\emph{(i) Physical prior.} The agent identifies the relevant physical quantity, the independent variables given by the physical condition, and a dependent variable that characterizes the outcome of the interaction (\eg, torque, the contact position, and the swing angle in \cref{fig:framework}).
\emph{(ii) Formulation.} The agent then formulates how the dependent variable follows from the independent ones, as a closed-form expression where one exists and as a qualitative rule otherwise. The formulation predicts the outcome under the given condition and describes how the outcome changes with the condition.
\emph{(iii) Constraints.} Finally, the agent specifies constraints needed to reproduce the physical formulation in simulation, such as preventing a grasped object from slipping relative to the hand. The agent also determines parameter ranges that satisfy these constraints. For example, to model the sway of a rose, the hand--stem grasp is represented by a hinge with a torsion spring of stiffness $k=0.45\,\mathrm{N\,\cdot m/rad}$, allowing angular deflection while providing a restoring torque.\\
\textbf{Simulator modeling.}\quad 
Based on the result of the physical analysis, the agent builds a proxy scene (the object, the hand, and their coupling) in the MuJoCo simulator~\cite{todorov2012mujoco}. The details are shown in \ifdefined\preprint the appendix\else supplementary material\fi.\\
\textbf{Physics program.}\quad As shown in step P3 in \cref{fig:framework}, the agent then writes the simulation program, which converts the described action into a sequence of timed phases and drives the simulated hand through them.
The agent iteratively refines the program until the simulated outcome satisfies the specified constraints with the physical formulation.

\begin{figure}[t]
\centering
\includegraphics[width=\linewidth]{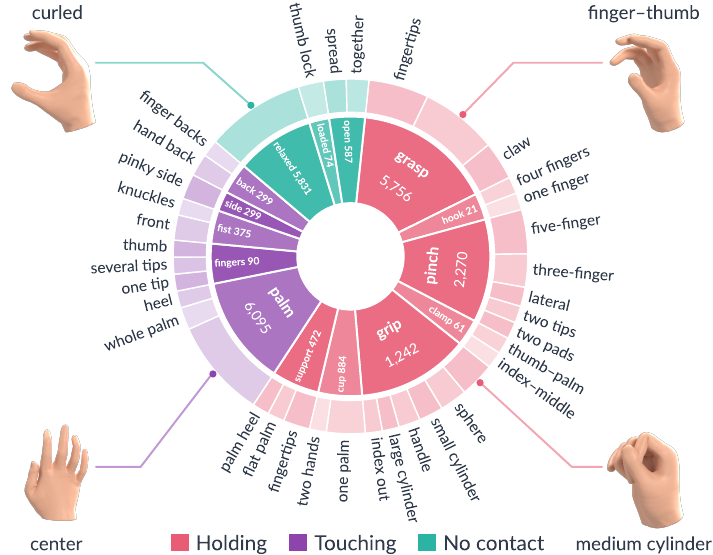}
\caption{\textbf{Statistics of interaction classes in the pre-defined motion zoo.}}
\label{fig:zoo}
\end{figure}
\subsection{Hand Agent}
\label{sec:method:hand}
\textbf{Pre-defined motion zoo.}\quad Following prior taxonomies of grasps~\cite{napier1956prehensile,cutkosky1989grasp,feix2016grasp,liu2014everydaygrasps,bullock2015yale} and hand--object interactions~\cite{bullock2013handcentric,rogez2015everydayhands,cho2024hograspnet}, we define 15 interaction classes in three groups (as shwon in \cref{fig:zoo}).
We then cut the hand motion of HOT3D~\cite{banerjee2025hot3d} into 16{,}814 three-second clips categorized by the hand shape. After manual verification, these clip-motion pairs form our pre-defined motion zoo.\\
\textbf{Interaction reasoning and retrieval.}\quad From the text description and the simulator modeling, the agent first infers the interaction class, the contact region on the object, and the motion (see Step H1 in \cref{fig:framework}).
It then retrieves a hand motion that fits the modeled objects from the pre-defined motion zoo (see Step H2   in \cref{fig:framework}).

\subsection{Physics-Conditioned Video Generation}
\label{sec:method:video}
\textbf{PhysState.}\quad The outputs of the Physics Agent and the Hand Agent are unified into a physical state, which serves as the only interface between explicit reasoning and video generation.
Executing the physics program with the retrieved hand motion yields the PhysState $\phys=\{s_t\}_{t=1}^{N}$, where $N$ is the number of video frames and each $s_t$ stores the poses of the objects, the hand joints, the contacts, the phase of the action, and the camera.
Then $\phys$ keeps the value of the outcome (\eg, the swing angle) for evaluation.
When first-frame image is not provided, it is generated from the text description. Finally, the camera is registered to the first frame $I_0$.\\
\textbf{Video generation.}\quad We first obtain a proxy video and a prompt from PhysState $\phys$.
The proxy video $V_p$ is a deterministic rendering of $\phys$, with the simpler objects and the hand skeleton.
The prompt $P$ is compiled from $\phys$ and describes the phases of the action, the physical condition, and the resulting outcome.
Finally, a pretrained Video2Video model $G$ then produces the final video $V=G(I_0,V_p,P)$.

\subsection{Physics-reward Optimization}
\label{sec:optimization}

\begin{figure}[!t]
\centering
\includegraphics[width=0.8\linewidth]{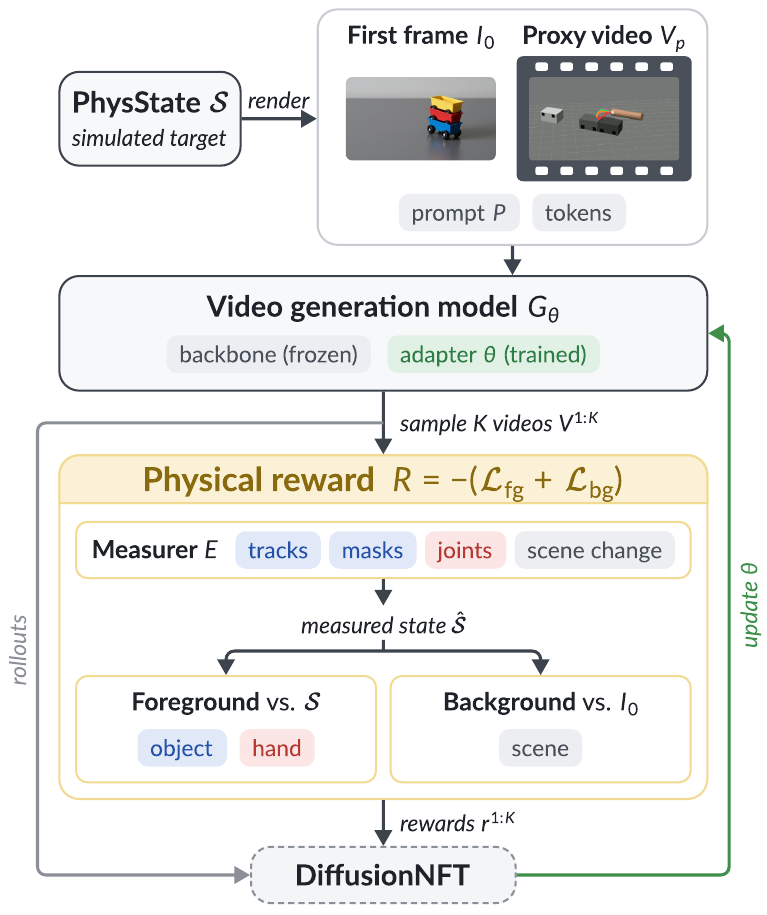}
\caption{\textbf{Optimization with a physical reward.} A measurer $E$ estimates the state $\hat{\phys}$ of each sampled video; the reward is computed on the foreground and the background.}
\vspace{-15pt}
\label{fig:rl}
\end{figure}

The pretrained model does not always follow $\phys$, and there is no ground-truth video to supervise it.
We therefore adapt the model with DiffusionNFT~\cite{zheng2025diffusionnft}, using rewards from the foreground and the background contexts(\cref{fig:rl}).\\
\textbf{Physical reward.}\quad Given a generated video $V$, a measurer $E$ estimates its physical state $\hat{\phys}=E(V)$, and the reward is computed on the foreground and the background of $V$,
\begin{equation}
R(\hat{\phys},\phys)=-\big(\mathcal{L}_{\mathrm{fg}}+\mathcal{L}_{\mathrm{bg}}\big),\qquad
\mathcal{L}_{\mathrm{fg}}=\mathcal{L}_{\mathrm{obj}}+\mathcal{L}_{\mathrm{hand}}.
\label{eq:reward}
\end{equation}
For the object, we localize it in the first frame with Grounding DINO~\cite{liu2024groundingdino}, segment it and propagate its mask with SAM~2~\cite{ravi2024sam2}, track points on it with CoTracker3~\cite{karaev2024cotracker3}, and fit a rigid pose to the tracks in every frame; $\mathcal{L}_{\mathrm{obj}}$ penalizes the deviation of this pose and of the mask from those in $\phys$.
For the hand, we estimate its position and orientation with MediaPipe Hands~\cite{zhang2020mediapipehands} in the frame where it first appears, and $\mathcal{L}_{\mathrm{hand}}$ penalizes their deviation from those in $V_p$.
In the following frames, it penalizes hand pixels that take the colors of the skeleton in $V_p$.
For the background, $\mathcal{L}_{\mathrm{bg}}$ penalizes its inconsistency with $I_0$ and across consecutive frames.\\
\textbf{Reward-driven adaptation.}\quad We freeze the pretrained model and only train a lightweight adapter with parameters $\theta$, which injects tokens to encode the object and hand trajectories of $\phys$ through zero-initialized gates.
The adapter maximizes the expected physical reward,
\begin{equation}
\mathcal{J}(\theta)=\E_{\xi}\big[R\big(E(V),\phys\big)\big],
\label{eq:objective}
\end{equation}
where $V=G_\theta(I_0,V_p,P;\xi)$ is the video generated by the adapted model $G_\theta$ from the sampling noise $\xi$.
Since $E$ is not differentiable, we optimize $\mathcal{J}$ with DiffusionNFT (details are provided in the \ifdefined\preprint appendix\else supplementary material\fi).
\subsection{Implementation Details}
\label{sec:implementation}
We build PhysGenHOI with MiniMax-H3~\cite{minimax2026h3} and generate videos with 20 sampling steps. Both agent uses GPT-6 Astra~\cite{openai2026gpt6astra}.
The proxy video is applied only in the first 14 steps (noise level $\sigma\ge0.85$).
The first frame is generated with Z-Image-Turbo~\cite{zimage2025} when not provided.
At inference, we apply structure guidance to follow the proxy more closely, $v=v_{\mathrm{base}}+w\,(v_{\mathrm{proxy}}-v_{\mathrm{base}})$ with $w=2$, where $v_{\mathrm{proxy}}$ and $v_{\mathrm{base}}$ are the velocities predicted with and without the proxy.
For optimization, the adapter is trained for 600 steps with groups of $K=4$ videos on 8 H200 GPUs.

\section{Experiments}
\label{sec:experiments}

\subsection{Datasets and Evaluation Metrics}
\label{sec:exp:data}
\begin{figure}[!t]
\centering
\includegraphics[width=\linewidth]{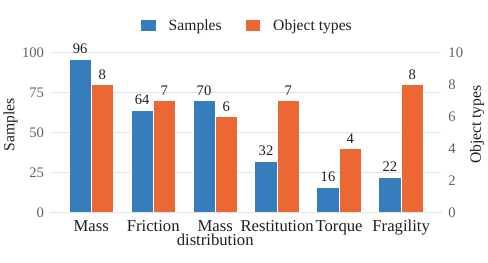}
\caption{\textbf{Dataset statistics.} Number of samples and of object types for each physical quantity.}
\label{fig:data}
\end{figure}

\textbf{Dataset.}\quad We construct a dataset of 300 hand--object interaction configurations over six physical quantities (\cref{fig:data}).
For each quantity, we first decide its visible outcomes, and then choose interaction types and objects that clearly exhibit them.
\begin{figure*}[p]
\centering
\includegraphics[width=\textwidth,height=0.96\textheight,keepaspectratio]{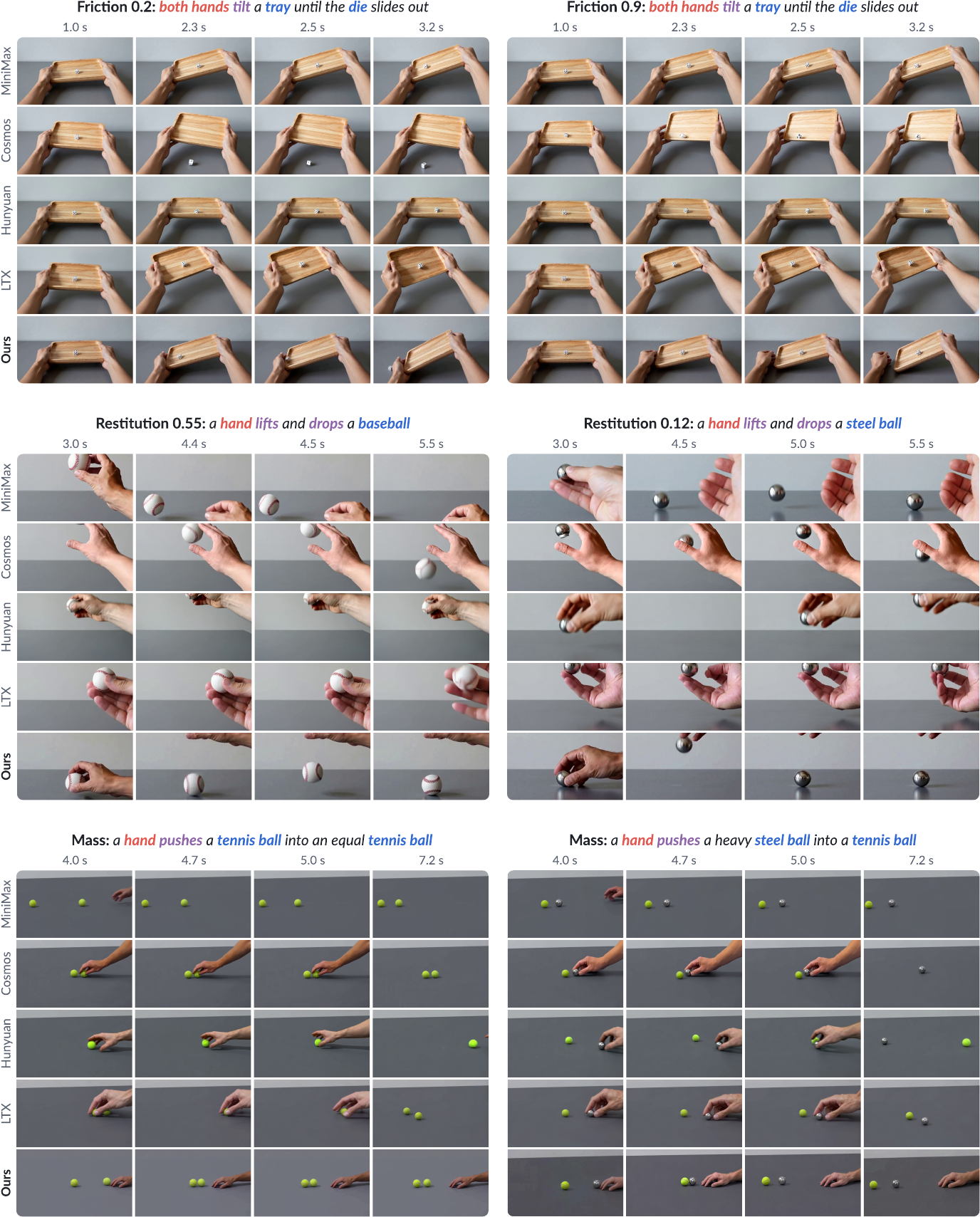}
\caption{\textbf{Qualitative comparison.} The samples of a group differ in a single physical quantity. PhysGenHOI keeps physical consistency.}
\label{fig:qual}
\end{figure*}
For each interaction, we vary only the target quantity and keep everything else fixed (\eg, tossing metal balls of five different masses with the same force). Each configuration comes with a text description, a physical condition, a first frame, its PhysState, and its camera trajectory. For dataset quality, we compare the proxy video with the real video in the same configuration to make sure that the physical process in the proxy video is correct.
%
\\
\textbf{Evaluation metrics.}\quad We evaluate physical correctness via both a human study (N=40) and a physical measurement.
\\
\emph{(i) Human study.}
We run a two-alternative forced-choice (2AFC) study. In each trial, a participant sees two conditions and two video rows, one from PhysGenHOI and one from a baseline, in random order. The participant picks the better row for physical consistency and realism.
\\
\emph{(ii) Physical measurement.}
Following prior work~\cite{kang2025howfar,geng2025motionprompting}, we track objects with point tracking~\cite{doersch2024bootstap} and segmentation~\cite{ravi2024sam2}, and measure three quantities from each generated video: the \textbf{distance} and the \textbf{angle} an object moves, and the \textbf{time} it starts and stops moving. We measure the same quantities in PhysState and compare them. For distance and angle, with measured value $\hat a$ and simulated value $a$, the score is $1-\min(|\hat a-a|/\max(|a|,\epsilon),1)$, where $\epsilon$ equals a quarter of the object’s size for distance and $3^\circ$ for angle. For time, with measured time $\hat t$ and simulated time $t$, the score is $1-\min(|\hat t-t|/T,1)$, where $T$ is the clip duration.
\textbf{Outcome agreement} compares each video with the simulation of its own condition, using the score above.
\textbf{Change agreement} checks whether the video changes with the condition as much as the simulation does. For the two most different conditions in each group, we score the change of each outcome between them in the same way as distance and angle, with $\epsilon=0.25$\,s for time. A video that does not change with the condition is scored close to 0.
We also report the Physics-IQ metrics~\cite{motamed2026physicsiq}, which compare where, when, and how much the video moves with the proxy video.\\
\textbf{Baselines.}\quad We compare with five video generation models: MiniMax-H3~\cite{minimax2026h3}, Cosmos~3~\cite{nvidia2026cosmos3}, HunyuanVideo~1.5~\cite{hunyuanvideo2025}, LTX-2.5~\cite{hacohen2025ltx2} and Goal Force~\cite{gillman2026goalforce}. The first four generate videos at 24 fps matching the proxy video duration. Goal Force can only generate 5-second videos at 16 fps, so we only report its physical measurements only for configurations with proxy videos of comparable duration.
\begin{table*}[t]
\centering
\caption{\textbf{Human study result.} Percentage (\%) of choices preferring our videos over each baseline ($>$50\% means that the human participants favor our generated videos). Each cell shows Physics\,/\,Realism. Physics: \emph{which videos correctly reflect the difference in physics?} Realism: \emph{which videos look more realistic?}}
\label{tab:human}
\begin{tabularx}{\textwidth}{@{}l*{7}{>{\centering\arraybackslash}X}}
\toprule
Ours vs. & Mass & Friction & Mass distr. & Restitution & Torque & Fragility & All \\
\midrule
MiniMax-H3~\cite{minimax2026h3} & 82.4\,/\,61.5 & 86.1\,/\,63.2 & 88.7\,/\,64.0 & 79.3\,/\,60.8 & 87.5\,/\,62.7 & 76.8\,/\,58.9 & 82.9\,/\,62.1 \\
Cosmos 3~\cite{nvidia2026cosmos3} & 83.0\,/\,62.4 & 84.6\,/\,64.1 & 88.1\,/\,64.8 & 80.2\,/\,61.7 & 87.9\,/\,63.5 & 77.4\,/\,59.8 & 83.5\,/\,62.7 \\
HunyuanVideo 1.5~\cite{hunyuanvideo2025} & 83.5\,/\,64.7 & 87.9\,/\,66.9 & 89.4\,/\,66.2 & 81.2\,/\,63.5 & 88.1\,/\,65.4 & 77.9\,/\,61.8 & 84.2\,/\,64.9 \\
LTX-2.5~\cite{hacohen2025ltx2} & 85.0\,/\,68.2 & 89.2\,/\,70.4 & 91.1\,/\,69.3 & 82.4\,/\,66.1 & 90.3\,/\,68.7 & 79.6\,/\,64.5 & 85.8\,/\,68.3 \\
\bottomrule
\end{tabularx}
\end{table*}

\begin{table*}[t]
\centering
\setlength{\tabcolsep}{2pt}
\caption{\textbf{Physical measurement result.} $^{\dagger}$: Only test on the sub dataset. \colorbox{FIRST}{Best} and \colorbox{SECOND}{second best} scores are highlighted.}
\label{tab:main}
\begin{tabularx}{\textwidth}{@{}l>{\hsize=1.10\hsize\centering\arraybackslash}X>{\hsize=0.85\hsize\centering\arraybackslash}X>{\hsize=0.85\hsize\centering\arraybackslash}X>{\hsize=1.10\hsize\centering\arraybackslash}X>{\hsize=0.85\hsize\centering\arraybackslash}X>{\hsize=0.85\hsize\centering\arraybackslash}X>{\hsize=1.00\hsize\centering\arraybackslash}X>{\hsize=1.40\hsize\centering\arraybackslash}X>{\hsize=1.00\hsize\centering\arraybackslash}X}
\toprule
 & \multicolumn{3}{c}{Outcome agreement $\uparrow$} & \multicolumn{3}{c}{Change agreement $\uparrow$} & \multicolumn{3}{c}{Physics-IQ IoU~\cite{motamed2026physicsiq} $\uparrow$} \\
\cmidrule(lr){2-4}\cmidrule(lr){5-7}\cmidrule(l){8-10}
Method & Distance & Angle & Time & Distance & Angle & Time & Spatial & Spatio-temp. & Weighted \\
\midrule
Goal Force~\cite{gillman2026goalforce}$^{\dagger}$ & 0.44 & 0.11 & 0.78 & \cellcolor{SECOND}0.29 & 0.09 & 0.33 & 0.25 & 0.08 & 0.12\\
\midrule
MiniMax-H3~\cite{minimax2026h3} & \cellcolor{SECOND}0.47 & \cellcolor{SECOND}0.41 & \cellcolor{SECOND}0.84 & 0.20 & \cellcolor{SECOND}0.28 & \cellcolor{SECOND}0.34 & \cellcolor{SECOND}0.33 & \cellcolor{SECOND}0.19 & \cellcolor{SECOND}0.15 \\
Cosmos 3~\cite{nvidia2026cosmos3} & \cellcolor{SECOND}0.47 & 0.28 & 0.81 & 0.20 & 0.24 & 0.33 & 0.32 & 0.15 & 0.12 \\
HunyuanVideo 1.5~\cite{hunyuanvideo2025} & 0.44 & 0.35 & 0.79 & 0.23 & 0.21 & 0.30 & \cellcolor{SECOND}0.33 & 0.09 & 0.11 \\
LTX-2.5~\cite{hacohen2025ltx2} & 0.46 & 0.25 & 0.77 & 0.19 & 0.25 & 0.29 & 0.30 & 0.09 & 0.10 \\
\midrule

PhysGenHOI (Ours) & \cellcolor{FIRST}0.86 & \cellcolor{FIRST}0.79 & \cellcolor{FIRST}0.94 & \cellcolor{FIRST}0.76 & \cellcolor{FIRST}0.70 & \cellcolor{FIRST}0.61 & \cellcolor{FIRST}0.44 & \cellcolor{FIRST}0.46 & \cellcolor{FIRST}0.25 \\
\bottomrule
\end{tabularx}
\end{table*}

\subsection{Qualitative Analysis}
\label{sec:exp:analysis}
\cref{fig:qual} compares the methods on three physical quantities, and \cref{tab:human} reports the result of human study.\\
\textbf{Realism and physical correctness pull against each other.}\quad Baselines often produce implausible motion or contact. In \Cref{fig:qual}, HunyuanVideo~1.5 and LTX-2.5 keep objects in the hand instead of letting them fall. MiniMax-H3 makes the baseball bounce sideways across the table and out of view. Cosmos~3 still holds the baseball at 4.5\,s and lets it go later. PhysGenHOI produces free fall after release and keeps the die on the tray until it can slide over the rim. Participants also judge our videos as more realistic than each baseline in 62.1--68.3\% of comparisons, as indicated in \cref{tab:human}\\
\textbf{Models ignore the condition when the first frame does not show it.}\quad Baselines often generate similar outcomes even when the physical condition changes. As shown in \cref{fig:qual}, three baselines keep the die on the tray through 3.2\,s at both friction values. PhysGenHOI instead follows the simulated differences: by 3.2\,s the die has slid out at friction 0.2 but is still on the tray at friction 0.9; the baseball rebounds while the steel ball does not; and a tennis ball rolls a short distance when struck by an equal tennis ball but much farther when struck by the heavy steel ball. Across all six quantities, participants prefer our videos in 82.9--85.8\% of comparisons. The preference is strongest for mass distribution, torque, and friction, whose effects are not apparent from the first frame.

\subsection{Quantitative Analysis}
\label{sec:exp:physical}
\label{sec:exp:human}
\textbf{Timing agreement alone does not establish motion consistency.}\quad
Baselines achieve time outcome agreement of 0.77--0.84, but their distance and angle agreement reach at most 0.47 and 0.41, respectively.
Their spatial-temporal IoU also remains low at 0.09--0.19, showing that agreement on the measured timing does not necessarily extend to the full motion.
The baseball bouncing away across the table in MiniMax-H3 illustrates this inconsistency (\cref{fig:qual}).
PhysGenHOI achieves outcome agreement of 0.94, 0.86, and 0.79 for time, distance, and angle, respectively, alongside a spatiotemporal IoU of 0.46.
Since Physics-IQ is independent of our physical measurement, these complementary metrics further support closer alignment with simulated motion.\\
\textbf{Baselines respond weakly to changes in physical conditions.}\quad
Baseline change agreement ranges from 0.19 to 0.34, consistent with the similar outcomes across different conditions in~\cref{fig:qual}.
PhysGenHOI reaches 0.76, 0.70, and 0.61 for distance, angle, and time, respectively, indicating greater sensitivity to the specified conditions.
Compared with MiniMax-H3, PhysGenHOI improves the distance outcome agreement (0.47 to 0.86) and distance change agreement (0.20 to 0.76).

\newcommand{\PGap}{9pt}
\newcommand{\PCap}{8pt}
\newcommand{\PEnd}{6pt}
\newcommand{\PRow}{1}
\begin{table}[!t]
\centering\setlength{\tabcolsep}{2pt}\captionsetup{skip=\PCap}\renewcommand{\arraystretch}{\PRow}
\captionsetup{position=top}\captionof{table}{\textbf{Ablation of the framework.} Hand: hand in the proxy; Ref.: refinement loop of the Physics Agent; VIP: values in the prompt; Guid.: structure guidance. Every variant is optimized. Each value is the mean over the three metrics of its group in \cref{tab:main}.}
\label{tab:ablation}
\small
\begin{tabular*}{\linewidth}{@{\extracolsep{\fill}}ccccccc@{}}
\toprule
\multicolumn{4}{c}{Framework} & \multicolumn{2}{c}{Agreement } & Physics-IQ \\
\cmidrule(r){1-4}\cmidrule(lr){5-6}\cmidrule(l){7-7}
Hand & Ref. & VIP & Guid. & Outcome $\uparrow$& Change $\uparrow$& IoU $\uparrow$ \\
\midrule
 & \cmark & \cmark & \cmark & 0.78 & 0.58 & 0.29 \\
\cmark &  & \cmark & \cmark & 0.77 & 0.58 & 0.32 \\
\cmark & \cmark &  & \cmark & 0.84 & 0.66 & 0.37 \\
\cmark & \cmark & \cmark &  & 0.83 & 0.65 & 0.36 \\
\midrule
\cmark & \cmark & \cmark & \cmark & 0.86 & 0.69 & 0.38 \\
\bottomrule
\end{tabular*}
\par\vspace{\PGap}
\includegraphics[width=\linewidth]{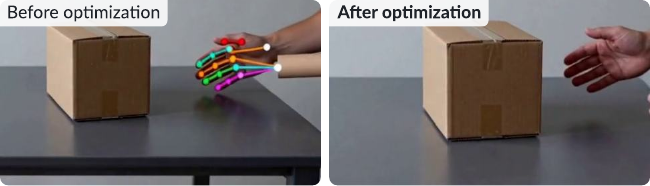}
\captionsetup{position=bottom}\captionof{figure}{\textbf{Before and after optimization.} Before, the proxy skeleton shows on the hands, colors leak onto the table.}
\label{fig:opt}
\vspace{-5pt}
\end{table}
\begin{table}[!t]
\centering\setlength{\tabcolsep}{2pt}\captionsetup{skip=\PCap}\renewcommand{\arraystretch}{\PRow}
\captionsetup{position=top}\captionof{table}{\textbf{Ablation of the optimization.} Each row removes one reward term; metrics as in \cref{tab:ablation}.}
\label{tab:ablation_opt}
\small
\begin{tabular*}{\linewidth}{@{\extracolsep{\fill}}cccccc@{}}
\toprule
\multicolumn{3}{c}{Reward} & \multicolumn{2}{c}{Agreement} & Physics-IQ \\
\cmidrule(r){1-3}\cmidrule(lr){4-5}\cmidrule(l){6-6}
$\mathcal{L}_{\mathrm{obj}}$ & $\mathcal{L}_{\mathrm{hand}}$ & $\mathcal{L}_{\mathrm{bg}}$ & Outcome $\uparrow$& Change $\uparrow$& IoU $\uparrow$ \\
\midrule
 & \cmark & \cmark & 0.81 & 0.63 & 0.37 \\
\cmark &  & \cmark & 0.83 & 0.64 & 0.34 \\
\cmark & \cmark &  & 0.85 & 0.68 & 0.34 \\
\midrule
\cmark & \cmark & \cmark & 0.86 & 0.69 & 0.38 \\
\bottomrule
\end{tabular*}
\par\vspace{\PGap}
\includegraphics[width=\linewidth]{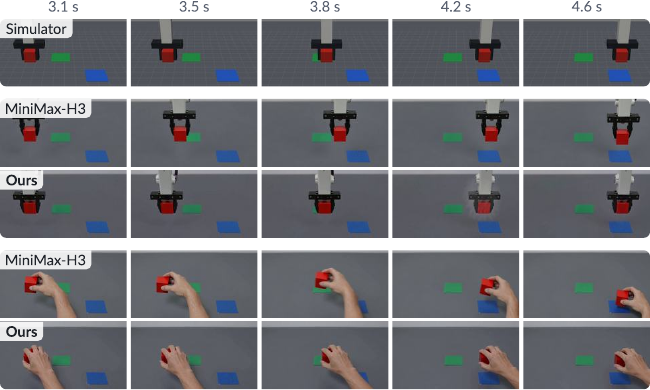}
\captionsetup{position=bottom}\captionof{figure}{\textbf{Generated human and robot pair videos.} First row: the simulator input. Below: the generated robot and human videos by MiniMax-H3 and PhysGenHOI.}
\label{fig:app}
\par\vspace{\PGap}
\captionsetup{position=top}\captionof{table}{\textbf{Human--robot pair generation.} Both scores are one minus a distance in the image plane, in cube widths (capped at 1): for Carry, between the cube and its simulated position; for Consistency, between the cube in the human video and in the robot video.\looseness=-1}
\label{tab:app}
\small
\begin{tabularx}{\linewidth}{@{}l@{\hspace{12pt}}>{\hsize=0.85\hsize\centering\arraybackslash}X>{\hsize=0.85\hsize\centering\arraybackslash}X>{\hsize=1.30\hsize\centering\arraybackslash}X@{}}
\toprule
\multirow{2}{*}{Method} & \multicolumn{2}{c}{Carry $\uparrow$} & Pair \\
\cmidrule(lr){2-3}\cmidrule(l){4-4}
 & Robot & Human & Consistency $\uparrow$ \\
\midrule
MiniMax-H3 & 0.17 & 0.20 & 0.30 \\
\midrule
PhysGenHOI (Ours) & \cellcolor{FIRST}0.62 & \cellcolor{FIRST}0.46 & \cellcolor{FIRST}0.82 \\
\bottomrule
\end{tabularx}
\par\vspace{-\PEnd}
\end{table}

\subsection{Ablation Studies}
\label{sec:exp:ablation}
As shown in \cref{tab:ablation}, every component of the framework contributes: the refinement loop of the Physics Agent (Ref.) and the hand in the proxy (Hand) matter most, while the values in the prompt (VIP) and structure guidance (Guid.) give smaller but consistent gains. For the optimization (\cref{tab:ablation_opt}), $\mathcal{L}_{\mathrm{obj}}$ matters most for the outcome agreement, while $\mathcal{L}_{\mathrm{hand}}$ and $\mathcal{L}_{\mathrm{bg}}$ matter most for the Physics-IQ IoU, keeping the hand on its path and suppressing motion in content absent from the first frame. The optimization also removes proxy artifacts from the generated video (\cref{fig:opt}).

\subsection{Exploring PhysGenHOI for Robot Learning}
\label{sec:application}
Recent work aligns human and robot embodiments with paired videos of the same task~\cite{zhu2026harpvla,xu2026lidea,xie2026human2robot,song2025mitty}.
However, such paired data are scarce, especially frame-aligned pairs, since a pair requires the human and the robot to perform the same motion on the same object~\cite{ci2025h2rgrounder,fang2024rh20t}.
We attempt to use PhysGenHOI to generate this pair data (as shown in~\cref{fig:app}) for a pick-and-place task, where human and the robot video follow the same object trajectory and are aligned frame by frame.
As shown in~\cref{tab:app}, PhysGenHOI follows the simulated trajectory more closely than MiniMax-H3 in both the robot and the human video, leading to more consistencies between the two videos
This demonstration implies that PhysGenHOI enables more effective generation of video pairs, providing a scalable solution for robot learning.

\section{Conclusion}
We propose PhysGenHOI, a framework that generates hand–object interaction videos consistent with a given physical condition.
Physical reasoning and hand-motion retrieval form PhysState, which conditions a pretrained video model. A physics-reward optimization further aligns the generated videos with PhysState.
Experiments show improvements over state-of-the-art baselines and demonstrate the capabilities of generating frame-aligned human--robot video pairs.
\\
\textit{Limitations and future work.}\quad PhysGenHOI has limited support for dexterous hand manipulation and interactions with articulated objects.
Future work will explore more detailed modeling of finger motion, hand--object contact, and object articulation to generate more complex hand--object interactions.\looseness=-1

\label{sec:conclusion}

{\small
\bibliographystyle{ieeenat_fullname}
\bibliography{main}}
\clearpage
\section*{Appendix}
\appendix
\renewcommand{\theequation}{S\arabic{equation}}
\renewcommand{\thetable}{S\arabic{table}}
\renewcommand{\thefigure}{S\arabic{figure}}
\setcounter{equation}{0}
\setcounter{table}{0}
\setcounter{figure}{0}

\noindent This \ifdefined\preprint appendix\else supplementary material\fi{} is organized as follows.
\cref{sec:supp:data} describes the dataset.
\cref{sec:supp:framework} gives the details of the framework: the simulator modeling of the Physics Agent, the motion zoo of the Hand Agent, and the proxy video.
\cref{sec:supp:opt} gives the details of the physics-reward optimization.
\cref{sec:supp:eval} gives the details of the evaluation.
\ifdefined\preprint
\textbf{More video results are provided on the project page.}
\else
\textbf{More video results are provided on a web page; please open \texttt{PhysGenHOI\_supp/index.html} to view them.}
\fi

\section{Dataset}
\label{sec:supp:data}
\textbf{Composition.}\quad The dataset contains 300 hand--object interaction configurations over six physical quantities: mass (96), friction (64), mass distribution (70), restitution (32), torque (16), and fragility (22).
Each quantity is covered by one or more interaction families, and each family has one visible outcome that the quantity changes (\cref{tab:outcomes}).
For example, mass is covered by lifting, tossing, pushing, striking, and collision, and its outcomes are the height an object is carried or tossed to and the distance it slides or travels.\\
\textbf{Groups.}\quad The configurations are organized in groups.
The configurations of a group share the action and the scene, and differ only in the target quantity, \eg, metal balls of five different masses tossed with the same force.
A group therefore shows how the outcome changes with the condition, which is what the change agreement of the main paper measures.\\
\textbf{Content of a configuration.}\quad Each configuration comes with a text description of the interaction, a physical condition, a first frame, its PhysState, and its camera trajectory.
The proxy video is rendered from PhysState, and is compared with a real video of the same configuration to make sure that the physical process is correct.

\begin{table}[t]
\centering
\setlength{\tabcolsep}{3pt}
\caption{\textbf{Interaction families and outcomes of the dataset.} The interaction families that cover each physical quantity, and the outcome that the quantity changes in each family.}
\label{tab:outcomes}
\begin{tabularx}{\linewidth}{@{}l>{\raggedright}p{0.20\linewidth}>{\raggedright\arraybackslash}X@{}}
\toprule
Quantity & Family & Outcome \\
\midrule
Mass & lift & height held during the carry \\
 & toss & highest rise after release \\
 & push, strike & sliding distance \\
 & collision & travel of the struck ball \\
\midrule
Friction & push & sliding distance \\
 & drag & largest lag angle of the rod \\
 & tilt & tray angle when the content starts to slide \\
 & tablecloth & travel of the book \\
 & ramp & distance slid back down the ramp \\
\midrule
Mass distr. & droop & final droop angle \\
 & cradle & final tilt angle \\
 & tip & largest tilt while pushed \\
\midrule
Restitution & drop & height of the first rebound \\
\midrule
Torque & shake & largest swing angle \\
 & topple & final tilt angle \\
\midrule
Fragility & place & time of the key events \\
\bottomrule
\end{tabularx}
\end{table}

\section{Framework}
\label{sec:supp:framework}

\subsection{Physics Agent: Simulator Modeling}
\label{sec:supp:modeling}
The Physics Agent builds the proxy scene in MuJoCo~\cite{todorov2012mujoco} from three components, the object, the hand, and their coupling.
For each component, it selects the simplest model that satisfies the constraints derived by the physical analysis (\cref{tab:model}).\\
\textbf{Object.}\quad An object is a single box by default.
It is split into rigidly joined parts only when the contacted part is markedly thinner than the rest, \eg, the stem and the bloom of a rose.
Its physical properties are specified by the physical condition or inferred from the text description.
Its visual appearance is not modeled, since it is given by the first frame.\\
\textbf{Hand.}\quad The hand is a single rigid body.
It is driven by an external force when the outcome depends on how strongly the hand acts, in which case the motion of the hand is itself part of the simulated outcome.
It follows a prescribed trajectory when the acceleration of the hand is what drives the object.\\
\textbf{Coupling.}\quad The connection between the hand and the object is the one that the constraints require: a rigid hold when the object moves with the hand, a hinge with a torsion spring when the object rotates while it is held, and a frictional contact when the hand pushes or supports the object.\\
\textbf{Scene.}\quad Every scene also contains a table, a wall, and a camera.
The same description of an object or an action always yields the same model and the same driving parameters, so the configurations of a group differ only in the target quantity.

\begin{table}[t]
\centering
\setlength{\tabcolsep}{4pt}
\caption{\textbf{Simulator modeling.} Modeling options for each component of the proxy scene, and the condition under which the Physics Agent selects each option.}
\label{tab:model}
\begin{tabularx}{\linewidth}{@{}l>{\raggedright}p{0.36\linewidth}>{\raggedright\arraybackslash}X@{}}
\toprule
Component & Option & Selected when \\
\midrule
Object & single box & default \\
 & rigidly joined boxes & contacted part is thinner \\
\midrule
Hand & force-driven body & outcome depends on the force \\
 & trajectory-driven body & hand acceleration is the cause \\
\midrule
Coupling & rigid hold & object moves with the hand \\
 & torsion-spring hinge & object rotates while held \\
 & frictional contact & hand pushes or supports \\
\midrule
Scene & table, wall, camera & always \\
\bottomrule
\end{tabularx}
\end{table}

\subsection{Hand Agent: Motion Zoo}
\label{sec:supp:zoo}
\textbf{Source.}\quad The motion zoo is built from the motion capture of HOT3D~\cite{banerjee2025hot3d}.
From every recording we keep the 21 joints of both hands in each frame, and mirror left hands to right hands.
Each hand sequence is cut into clips of three seconds (90 frames at 30\,fps) with a stride of one second, which gives 16{,}814 clips.\\
\textbf{Interaction classes.}\quad The 15 interaction classes fall in three groups, holding, touching, and no contact, and each class has several forms (\cref{tab:hand_forms}).
A clip is labeled from the hand shape: the flexion of each finger, the spread between the fingers, the distances from the thumb tip to the other fingertips, and the direction of the palm, with all distances normalized by the palm length.
A clip may carry several labels, since one hand shape can serve more than one class, \eg, a flat hand with the fingers together can touch with the palm, the side, or the back of the hand.
The labels are then verified manually.\\
\textbf{Fitting to the object.}\quad Among the clips of the inferred class, the Hand Agent searches for the frame and the hand pose in which the thumb and the fingers meet opposite faces of the object, the wrist points along the arm, and no bone enters the object.
The finger joints are then bent within a small range until the fingertips touch the surface.
The fitted hand enters from outside the frame along a smooth path, and replays the recorded finger motion as it closes on the object.

\begin{table}[t]
\centering
\setlength{\tabcolsep}{3pt}
\caption{\textbf{Interaction classes of the motion zoo.} The 15 classes in three groups, with the forms of each class.}
\label{tab:hand_forms}
\begin{tabularx}{\linewidth}{@{}l>{\raggedright}p{0.16\linewidth}>{\raggedright\arraybackslash}X@{}}
\toprule
Group & Class & Forms \\
\midrule
Holding & grasp & claw with spread fingers; fingers against thumb; fingertips \\
 & grip & cylinder of large, medium, or small diameter; handle; sphere; index finger extended \\
 & pinch & two fingertips; two finger pads; three fingers; five fingers; lateral \\
 & clamp & between index and middle finger; between thumb and palm \\
 & support & flat palm; fingertips; heel of the palm \\
 & cup & one curved palm; two hands \\
 & hook & four fingers; one finger \\
\midrule
Touching & palm & whole palm; center; heel \\
 & side & little-finger side \\
 & back & back of the hand; back of the fingers \\
 & fingers & one fingertip; several fingertips; thumb \\
 & fist & front of the fist; knuckles \\
\midrule
No contact & open & fingers spread; fingers together \\
 & relaxed & slightly curled \\
 & loaded & thumb holding back a finger \\
\bottomrule
\end{tabularx}
\end{table}

\subsection{Proxy Video}
\label{sec:supp:proxy}
The proxy video is a deterministic rendering of PhysState from the registered camera.
Objects are drawn as their simulated primitives, colored by their state in each frame: purple when stationary, yellow when driven by the hand, and blue when moving freely.
The hand is drawn as its skeleton.
The prompt is compiled from the same PhysState, so the phases, the condition, and the outcome that it describes match the proxy video.

\section{Physics-Reward Optimization}
\label{sec:supp:opt}
The measurer $E$ is not differentiable, so the reward cannot be backpropagated to the adapter.
We therefore train the adapter with DiffusionNFT~\cite{zheng2025diffusionnft}, which needs only the reward value of each sampled video.
We use the algorithm without modification.\\
\textbf{Training step.}\quad We keep the trainable adapter $\theta$ and a moving average of it, $\bar\theta$, which is used for sampling.
For each condition, the model with $\bar\theta$ generates a group of $K$ videos from different noises, and the measurer gives each video its reward $R_k$ (Eq.~(1) of the main paper).
Each video is then weighted by its reward relative to the group,
\begin{equation}
r_k=\frac{1}{2}+\frac{1}{2}\,\mathrm{clip}\Big(\frac{R_k-\bar R}{\rho},\,-1,\,1\Big),
\label{eq:optimality}
\end{equation}
where $\bar R$ is the mean reward of the group and $\rho$ is a global reward scale.
A video that follows PhysState better than the rest of its group has $r_k>\frac{1}{2}$.\\
\textbf{Loss.}\quad The latent $x_0$ of each sampled video is re-noised to $x_\sigma=(1-\sigma)x_0+\sigma\varepsilon$, with target velocity $v^\star=x_0-\varepsilon$.
With $v_\theta$ and $v_{\bar\theta}$ the velocities predicted with the two adapters, and $v_\theta^{\pm}=v_{\bar\theta}\pm\beta\,(v_\theta-v_{\bar\theta})$, the adapter is trained with
\begin{equation}
\mathcal{L}(\theta)=\E\Big[\,r\,\big\|v_\theta^{+}-v^\star\big\|^2+(1-r)\,\big\|v_\theta^{-}-v^\star\big\|^2\,\Big],
\label{eq:nft}
\end{equation}
where $r$ is the weight of the video that $x_0$ comes from.
The loss moves the prediction toward the videos with higher reward and away from those with lower reward, while the pretrained model stays frozen.\\
\textbf{Configuration.}\quad \cref{tab:config} lists the training configuration.
Rollouts use the sampler of inference, with 20 steps and the proxy video in the first 14 steps.
Structure guidance is used only at inference, so that $v_{\bar\theta}$ is the velocity that generated the rollouts~\cite{liu2026guidancenft}.

\begin{table}[t]
\centering
\caption{\textbf{Configuration of the physics-reward optimization.}}
\label{tab:config}
\small
\begin{tabular*}{\linewidth}{@{\extracolsep{\fill}}ll@{}}
\toprule
Setting & Value \\
\midrule
Base model & MiniMax-H3 (frozen) \\
Trainable parameters & adapter: gates, rank-64 LoRA \\
Sampling steps & 20 \\
Proxy window & first 14 steps ($\sigma\ge0.85$) \\
Structure guidance $w$ & 1 (training),\; 2 (inference) \\
Group size $K$ & 4 \\
Noise levels per video & 2 \\
$\beta$ & 1 \\
Optimizer & AdamW, gradient clip 1 \\
Learning rate & $10^{-4}$ (gates: $10^{-3}$) \\
Warm-up\,/\,training steps & 20\,/\,600 \\
Hardware & 8 H200 GPUs \\
\bottomrule
\end{tabular*}
\end{table}

\section{Evaluation}
\label{sec:supp:eval}

\subsection{Physical Measurement}
\label{sec:supp:measure}
\textbf{Outcomes.}\quad Each object is tracked with BootsTAPIR~\cite{doersch2024bootstap} and segmented with SAM~2~\cite{ravi2024sam2}, and its pose is fitted to the tracks.
The measured pose and the pose in PhysState are projected with the same camera, and the outcome of the interaction family (\cref{tab:outcomes}) is computed from both, giving the measured value $\hat a$ and the simulated value $a$.
Distances are in pixels, and angles are the rotation of a body axis in the image.
A family whose outcome is not a distance also yields the largest image displacement of the object as its distance.\\
\textbf{Key events.}\quad The time metric uses the frame at which an object starts to move and the frame at which it comes to rest.
Both are found on the mean displacement of the tracked points, median-filtered over five frames, and an event needs three consecutive frames above the threshold.\\
\textbf{Agreement.}\quad The outcome agreement and the change agreement are computed from these values with the scores given in Sec.~4.1 of the main paper.

\subsection{Physics-IQ}
\label{sec:supp:piq}
We use the official motion masks and metrics of Physics-IQ~\cite{motamed2026physicsiq}, \ie, the spatial, the spatiotemporal, and the weighted spatial IoU, with the proxy video as the reference in place of a real recording.

\subsection{Human Study}
\label{sec:supp:human}
We recruit 40 participants, 20 male and 20 female, aged 21 to 25.
Each trial shows the two physical conditions of a pair and two rows of videos, one generated by PhysGenHOI and one by a baseline, in random order.

\end{document}